\documentclass[10pt,twocolumn,a4paper]{article}
\usepackage[margin=0.72in,columnsep=0.25in]{geometry}
\usepackage[T1]{fontenc}
\usepackage{times}
\usepackage{amsmath,amssymb}
\usepackage{graphicx}
\usepackage{booktabs,multirow}
\usepackage{xcolor}
\usepackage{tikz}
\usetikzlibrary{arrows.meta,positioning,fit,backgrounds,shapes.geometric}
\usepackage[numbers,sort&compress]{natbib}
\usepackage[hidelinks]{hyperref}
\usepackage[capitalise,noabbrev]{cleveref}
\usepackage{caption}
\usepackage{subcaption}
\usepackage{enumitem}
\usepackage{algorithm}
\usepackage{algpseudocode}
\usepackage{microtype}
\usepackage{balance}

\setlist{nosep,leftmargin=*}
\definecolor{pmgreen}{HTML}{1F7A3A}
\definecolor{pmyellow}{HTML}{F2D21B}
\definecolor{pmblue}{HTML}{1C7ED6}
\author{
\begin{tabular}{c c c c}
Dr Gaurav Bhardwaj\\
PaiByTwo Private Limited\\
grv09bh@gmail.com
\end{tabular}}

\title{\textbf{PaiMonitor: An End-to-End IoT and Deep-Learning Platform for Species-Level Insect Counting and Density Monitoring on Sticky Traps in Tomato Fields}}

\begin{document}
\maketitle

\begin{abstract}
Sticky traps are the cheapest, most widely used tool for monitoring flying insect pests, but manual counting and identification is slow, error-prone and too infrequent to catch outbreaks early, weakening Integrated Pest Management (IPM) in Indian farms. We present PaiMonitor, a low-cost, end-to-end smart trap. A solar-charged device in a rugged ABS/3D-printed housing photographs a yellow or blue pheromone sticky trap every hour with a Raspberry Pi camera, logs environmental sensor data, and uses a servo actuator to replace the trap sheet every 48\,h. Images are uploaded to AWS S3, analysed by a deep-learning detector for five tomato pests (whitefly, thrips, aphid, jassid/leafhopper and moth), and shown on a role-based web dashboard for farmers and administrators. The detector is a YOLO11n network (2.6M parameters) run on overlapping $640\times640$ tiles at ${\approx}10$\,px/mm, essential for 1--2\,mm insects. Lacking labelled field images, we train on a procedurally generated, domain-randomised sticky-trap dataset with explicit insect morphology, non-target distractors and camera artefacts. On held-out synthetic data it reaches mAP@50 of 0.976 and 98.5\% per-species count accuracy on full-size trap images, up from 13.5\% (whole image at 640\,px) and 83.8\% (1280\,px) without tiling. Because traps accumulate insects, a segmentation-and-monotone-smoothing method converts noisy cumulative hourly counts into daily new catches and automatically detects unannounced sheet replacements. In a simulation of three devices over six days (219 images), it cuts daily per-species absolute error to 0.33 insects, versus 0.46 for naive differencing. The pipeline processes an image in 1.37\,s on two CPU cores. The key remaining step before field deployment is validation on real labelled PaiMonitor images.
\end{abstract}



\maketitle

\section{\textbf{Introduction}}
\subsection{\textbf{Integrated Pest Management and the Need of Insect Monitoring}}

  Insect pests pose a persistent threat to agriculture, impacting open crop fields, greenhouses, and orchards alike. If not managed on time, pest infestations can cause severe crop damage, resulting in significant economic losses and affecting agricultural productivity. Traditional methods of pest monitoring, which rely heavily on manual scouting, are labor-intensive, time-consuming, and offer limited spatial and temporal resolution \cite{baars2021integrated}. In this context, technological advancements such as remote sensing, camera-equipped traps, and the Internet of Things (IoT) offer promising alternatives for improving pest surveillance systems, especially in countries like India, where precision agriculture is still evolving \cite{preti2021insect}. Efficient pest monitoring is not only essential for immediate pest control, but it also plays a crucial role in predicting outbreaks and optimizing the use of insecticides, supporting more sustainable integrated pest management (IPM) strategies \cite{dent2000insect}.

\subsection{\textbf{Challenges in Traditional Pest Monitoring}}

Insect pest monitoring is traditionally carried out through methods like visual inspection, suction traps, pitfall traps, and pheromone traps or color-baited sticky traps \cite{suckling2016}. Although these techniques are widely used, they require experienced personnel to physically inspect each trap regularly, assess the presence of the pest, and identify the species \cite{southwood2000}. Additional methods, such as canopy beating and damage assessment, also require direct field visits \cite{fischnaller2017}. Such manual processes are time-consuming, labor-intensive, and often inefficient, especially when infestation levels are low. They suffer from low spatial and temporal resolution, potential observer bias, and delayed data analysis, which can hinder timely pest control decisions.

\subsection{\textbf{Growing concern for the overreliance on insectiscides}}

Despite their widespread use in agriculture for many decades, pesticides, including insecticides and herbicides, come with significant limitations. While herbicides are used to suppress unwanted plant growth and insecticides help manage insect pests, excessive reliance on chemical control methods has raised serious concerns. These substances contribute to environmental degradation, affecting soil health, water bodies, and non-target organisms, and can also pose threats to human and animal health \cite{eloirdi2024pesticides}. Although advancements in formulation have made modern pesticides more targeted and faster to degrade, the fundamental issues of overuse and ecological impact remain. Therefore, sustainable alternatives such as real-time insect monitoring devices are urgently needed. These technologies can reduce unnecessary pesticide applications by enabling early detection and localized response, ultimately supporting integrated pest management strategies and reducing ecological harm.

\subsection{\textbf{Ecological and health hazards of excessive pesticide use in India}}

The excessive and unregulated use of chemical pesticides has led to severe public health and environmental consequences in many developing countries. In India, cases of fatal poisoning from aluminum phosphide and organophosphorus insecticides have been reported \cite{parmar2015aluminum}. Pesticide residues have also been detected in surface waters and agricultural soils at concentrations exceeding safety thresholds \cite{sarker2021organochlorine}. These issues emphasize the urgent need for precision-based pest monitoring solutions that can reduce reliance on chemical controls.

Frequent pesticide use has led to public and marine health hazards in many developing nations, with cases of fatal poisoning and contamination of water bodies widely reported in India and beyond \cite{eloirdi2024pesticides}.
The environmental contamination due to persistent release of pesticide residues in soil and water, as seen in Indian rivers and surface waters, highlights the need for more targeted and environmentally conscious pest management solutions \cite{eloirdi2024pesticides}.  
\\
Blanket chemical spraying is an inefficient application of insecticides that not only fails to eliminate pest populations completely but also contributes to their wastage and the imbalance in our ecosystem, underlining the need for real-time monitoring systems \cite{eloirdi2024pesticides}. 
\\
Hence, the reliance on highly toxic insecticides in resource-limited settings increases both economic and public health burdens, making cost-effective monitoring technologies a more viable long-term alternative \cite{eloirdi2024pesticides}.
The sustainable emerging approaches, such as pheromone traps and biopesticides, are gathering attention as safer alternatives, paving the way for AI-enabled insect monitoring devices that can optimize intervention timing and reduce chemical usage \cite{eloirdi2024pesticides}.

\subsection{\textbf{Limitations of Traditional Monitoring and the Need for Automation}}
While pest monitoring is a critical component of Integrated Pest Management (IPM), it is not sufficient on its own to control infestations or guide timely interventions. Studies have shown that manual methods—such as sticky trap inspections—are prone to inconsistencies caused by variations in inspection intervals, trap placement, environmental conditions, and human error. These inconsistencies often result in unreliable or delayed responses, particularly in large or remote agricultural fields. Furthermore, manually collected data frequently lacks standardization, making it difficult to compare across time or regions. As highlighted by Baars and Henderson (2021), pest data is often underutilized due to the absence of automation and actionable interpretation \cite{baars2021integrated}.

To address these gaps, our proposed system introduces a fully automated insect trap equipped with a camera and AI analytics, capable of capturing, processing, and transmitting pest data in real time. By eliminating observer bias and introducing consistent, high-frequency image capture, the system transforms static monitoring into a dynamic decision-making tool. Inspired by calls for dashboard-based pest visualization and standardized indices such as the Pest Occurrence Index (POI), our device further enhances usability by enabling data-driven decisions tailored to local contexts. This approach not only supports timely intervention but also helps reduce dependency on blanket insecticide use, aligning with sustainable IPM goals.

\subsection{\textbf{Toward Smart, Sustainable Pest Monitoring: Purpose of This Study}}
Recent advancements in the Internet of Things (IoT), Artificial Intelligence (AI), and cyber-physical systems have enabled the development of smart agriculture tools that enhance crop health monitoring and decision-making precision \cite{wolfert2017big, adebayo2021ai}. These technologies offer an opportunity to replace reactive, chemical-based pest management with predictive and sustainable strategies. However, most existing smart insect traps, such as Trapview and FarmSense, remain inaccessible in India due to high costs, limited adaptability to local conditions, or lack of large-scale deployment.

To bridge this gap, we introduce PaiMonitor, a novel AI-powered insect monitoring device specifically designed for Indian agriculture. Tested and deployed at ICAR research fields, the device features an automated sticky trap replacement mechanism, a Raspberry Pi camera that captures hourly images of trapped insects, and a sensor array to log soil moisture, humidity, and temperature. Powered by solar energy and built with 3D-printed components for cost-efficiency, PaiMonitor provides real-time pest insights, reduces insecticide usage, and minimizes manual labor. This paper presents the design, deployment, and innovation behind PaiMonitor, emphasizing its role in promoting precision-based and environmentally sustainable pest management in India.

\section{\textbf{Related Work}}
\subsection{Brief overview of existing global smart traps}
Camera-equipped insect traps, though a relatively recent innovation in agriculture, especially in the Indian context typically consist of two core components: hardware and software. The hardware module includes the structural framework of the device, which houses the camera, a data transmission unit (such as a modem), and a power supply—commonly solar-powered for field deployment. In addition, the hardware provides a designated compartment for bait materials, such as pheromones or food attractants, which are essential to lure and capture the target species of insects \cite{preti2021insect}. The software module functions as a repository for storing all images captured by the device. It employs machine learning algorithms to analyze the visual data, identify insect species based on their taxonomic characteristics, and quantify the number of individuals detected in each image \cite{preti2021insect}.Trap designs can be different based on the different target pests that we are monitoring. 

\subsection{\textbf{Technological Foundations of Smart Pest Monitoring}}
Recent advancements in smart sensors, artificial intelligence, and IoT frameworks have laid the foundation for precision agriculture and automated pest monitoring. Smart sensors are currently in a wide use to monitor key agro-environmental variables such as soil moisture, temperature, humidity, and crop stress. According to Kim, Choi, and Kim (2024), sensor networks embedded within farmlands can deliver high-resolution spatial and temporal data that significantly improve irrigation and fertilization efficiency \cite{kim2024}. Similarly, Alharbi and Alam (2024) demonstrated how AI-powered IoT sensors supported real-time irrigation decisions, resulting in improved water use and yield outcomes \cite{alharbi2024}. 

Also, yield prediction and pest diagnostics have benefited greatly from artificial intelligence (AI). For instance, Jha et al. (2023) reviewed how machine learning and image processing models are being applied to automate crop disease detection and pest classification with notable accuracy \cite{jha2023}. The studies by Kumar and Singh (2023) and Ahmed and Tufail (2022) further highlighted the use of supervised learning and data fusion techniques for disease prediction and optimization of planting strategy \cite{ahmed2022} \cite{kumar2023}. 

Efficient real-time agricultural data collection and analysis are made possible by IoT designs when combined with edge computing and cloud connectivity. As Zhang et al. (2024) explain, edge-enabled IoT platforms can reduce latency and improve the responsiveness of pest control systems. Smart irrigation systems proposed by Khanna and Kaur (2022), for example, use real-time environmental inputs to adjust water usage dynamically, saving up to 30\% water without compromising crop health \cite{zhang2024} \cite{tatiya2025}. 

Despite these advancements, challenges remain, particularly regarding the high cost of sensor deployments, energy consumption in rural settings, and limited internet access in remote farms. These practical issues have guided the development of cost-efficient, localized devices like the PaiMonitor, which are specifically designed to address the technological and infrastructural constraints of Indian agriculture.

\section{\textbf{Global Innovations and the Need for Indigenous Smart Traps}}

Several studies have introduced prototypes of smart traps that integrate sticky liners and camera systems---primarily aimed at capturing and monitoring adult moths, as many lepidopteran species are attracted to pheromones over long distances \cite{suckling2016}. For example, Guarnieri et al. (2011) adapted a commercial Pomotrap\textsuperscript{\textregistered} (now marketed as Carpo\textsuperscript{\textregistered}) to develop an automated trap for tracking \textit{Cydia pomonella} (codling moth) in apple orchards by adding image capture and data transmission capabilities.

Similarly, \"{U}nl\"{u} et al. proposed a delta-shaped trap equipped with a high-definition digital camera, solar power, battery system, and GPRS connectivity to monitor \textit{Lobesia botrana} (European grapevine moth) in vineyards. Shaked et al. (2018) extended this concept to Mediterranean fruit flies (\textit{Ceratitis capitata}) using a modified Jackson trap with built-in camera hardware.

Other trap models have also been adapted: Doitsidis et al. (2017) used a camera-fitted McPhail trap to remotely monitor olive fruit flies (\textit{Bactrocera oleae}), L\'opez et al. (2012) enhanced a bucket trap for red palm weevils (\textit{Rhynchophorus ferrugineus}) with imaging sensors, and Selby et al. (2014) fitted the standard pyramid trap for plum curculio with a digital camera. Additionally, Rassati et al. (2016) integrated cameras into multifunnel traps to track forest beetles such as longhorn (\textit{Cerambycidae}) and bark beetles (\textit{Scolytinae}).

Across these designs, a consistent priority has been to preserve the original dimensions and entrances of the traps---ensuring that trap modifications (like adding cameras or electronics) do not affect pest capture efficiency. For instance, Guarnieri et al. (2011) demonstrated that despite the addition of an electronic housing unit, the modified trap performed just as effectively as the commercial version, capturing the same number of pests.

\section{\textbf{Evidence of Pest Outbreaks and Policy Momentum in India}}
One of the major threats to food security is the invasion of food crops by pests and insects. With the increase in global trade of agriculture, the introduction of exotic crop pests has increased over the years. Such emerging insect pests are usually the ones whose geographical area increases considerably with time.  Some defoliators and sucking type of insect pests have emerged to be major threats to crops in India, commonly called as Whiteflies, leaf hoppers, aphids, mirid bugs, shootflies and mealybugs etc \cite{rathee2018emerging}. Over the years in India, pests such as \textit{Spodoptera litura} have severely affected vegetables, cotton crops, and oilseeds. Hubner pest, scientifically called \textit{Helicoverpa armigera} has affected many crops and pulses and is known to be one of the most deadly pests in India, feeding on sorghum grains during their milky stage and boring into the capitulum of sunflower, destroying its growing seeds. \textit{Pieris brassicae } affects crucifers and \textit{Atherigona} spp
affects spring maize crops. In 2011 it was reported that the rising prevalence of aphid infestations consisting of the pests \textit{Sitobion avenae}, \textit{Schizaphis graminum} and \textit{Rhopalosiphum
maidis} reported to affect wheat, oat and barley \cite{arora2013climate}. \textit{Creontiades biseratense} also known as the green mirid bug has emerged as a cotton pest of Karnataka, Andhra Pradesh and Maharashtra \cite{udikeri2012emerging}. Some of the major vegetables and fruits in North India such as mango, okra, apple, cucurbits, beans, citrus fruits etc have been infested by mites belonging to the Tetranychidae and Eriophyiidae families \cite{singh2011emerging}. A nut infestation in Thane, Maharashtra was reported in 2014 where  64.2-89.4\% crops were destroyed due to an invasive pest, the coconut eriophyid mite, \textit{A.
gurrreronis} \cite{bagde2014survey}. During the Kharif season of Punjab in 2007, the mealybug infested 30-40\% of the cotton crops which was worth Rs. 159 crores to cotton growers. Despite the increased use of pesticides, in 2015 and 2016, Punjab again suffered a loss of 2/3rd cotton crop worth Rs. 4200 crores \cite{kranthi2016let}. 

\section{\textbf{Limitations of Existing Smart Traps and the Need for Indigenous Innovation}}

While several research groups have globally introduced innovative camera-equipped insect monitoring traps such as modified Pomotraps®, Jackson traps, and delta-shaped traps, majority of them are still in their prototype stages or are tailored for highly specific applications. As highlighted by Preti et al. (2021), most of these devices are developed for specifically structured orchards or vineyards in developed countries, and their implementation involves high-definition imaging, solar panels, and GPRS or cloud communication modules. Since these features are technically advanced, they come with significant cost implications. 

Most importantly, such designs are rarely optimized for the unique challenges of Indian agricultural fields, where smallholder farmers operate in resource-constrained environments with limited internet connectivity, financial constraints and technological infrastructure. Managing these advanced devices often requires proprietary software, stable internet, and a certain level of technical expertise—factors that make them difficult to implement across India’s rural farming communities. This highlights the urgent need for a locally developed, affordable, and easy-to-use smart trap that is tailored to the real-world conditions of Indian agriculture and accessible to the very farmers who need it most.

\section{\textbf{Device Architecture and Technical Specifications}} 
Our Insect monitoring device, also called as the PaiMonitor is specially designed for the Asia Pacific region's varied agricultural land. The smart trap is made of ABS plastic with a manual height adjustment system (lever-based). It weighs around 14 kg and has a dimension of 270 mm x 250 mm x 607 mm. The body of our device is 3D printed making it scalable and cost-effective for India. 

\subsection{\textbf{Hardware design}}
\subsection{Major trap design}
\begin{itemize}
    \item Control unit - This is the top box of the device that acts as the controller since it manages the entire system of the device. It contain components like microcontrollers (Raspberry pi, Arduino) power supply units, and possibly communication modules since the system is remotely operated. This control system is housed separately to keep it safe from environmental conditions such as dust and rain, and that would help maintain the device well and provide easy processing. 
    \item Insect Trap house - This is the middle section located just below the controller box that uses yellow sticky traps and a servo motor to trap the insects, hence the name. The servo motor moves the sticky traps, rotating or repositioning them to expose fresh areas when needed, ensuring the trap remains effective. This setup gives us precise control over the trap’s movements, whether it's based on a set schedule or triggered by sensors, keeping the sticky surface ready for continuous trapping with minimal intervention. 
    \item Bottom lifter - The bottom section features a scissor lift mechanism that provides vertical movement. The design incorporates pivoted arms connected in an “X” configuration, allowing for smooth lifting and lowering.  A  cylindrical actuator or lead screw is centrally located, likely providing the force needed to adjust the height of the trap.  The base of this section is wide and stable,  ensuring that the structure does not wobble or tip during operation.  The lifting system is designed for both stability and strength,  ensuring it can handle the weight of the insect trap and controller without sacrificing mobility. 
\end{itemize}

\subsection{\textbf{Sticky trap}} 
The sticky trap used for our device is a 'Barrix Magic Sticker Chromatic Trap', which is a yellow-colored sticky roll trap. This highly effective and chemical-free sticky trap uses color attraction technology to monitor and manage over  22  types of sucking pests,  including 
whiteflies, aphids, thrips, leaf miners, and fungus gnats. Each roll measures 6 inches in height and 30 feet in length, covering approximately 735 square feet. The trap leverages color optimization technology, tuned to wavelengths between 500–600 nm, closely mimicking the hues of plants and flowers that naturally attract pests. To ensure durability in field conditions, the trap is coated with a double-sided, waterproof, and non-drying adhesive. This glue maintains effectiveness even under high temperatures and rainy conditions, making it suitable for Indian agricultural climates. Additionally, the sticky surface is imprinted with a 1-inch grid, allowing for easier pest identification and counting. Its flexible roll format allows users to cut customized lengths based on the deployment needs.

\subsection{\textbf{Camera}}
The monitoring device is equipped with the Raspberry Pi Camera Arducam 12MP IMX708, a fixed-focus module based on the Raspberry Pi Camera Module 3 released in 2023. It features the Sony 11.9MP IMX708 image sensor, offering excellent image quality and responsiveness, especially suited for real-time field applications like pest monitoring.

This camera module supports full HD video and still image capture, along with HDR mode up to 3 megapixels, ensuring clarity even under variable lighting conditions. It uses a fixed-focus lens with an integrated IR-cut filter, which enables quicker and more stable focusing than traditional autofocus systems, crucial for capturing sharp images of fast-moving or small insect pests.

The module connects via the CSI interface of the Raspberry Pi and is fully compatible with libcamera and Picamera2 libraries for seamless software integration. Key specifications include:

Still Resolution: 11.9 MP

Video Capture: 2304×1296p @ 56fps; 2304×1296p @ 30fps with HDR; 1536×864p @ 120fps

Sensor Resolution: 4608 × 2592 pixels

Field of View: 75° (diagonal), 66° (horizontal), 41° (vertical)

Power Supply: Powered directly through the Raspberry Pi board

This versatile camera module, commonly used in surveillance, robotics, and real-time video processing applications, is ideal for capturing clear and consistent images of trapped insects in agricultural settings. 

\subsection{\textbf{Actuator: MG996R Servo Motor}}
The device employs an MG996R high-torque servo motor to drive the automatic replacement mechanism of the sticky trap. This metal-geared servo is known for its durability, precision, and strength, making it highly suitable for field conditions where reliability is critical.

The servo motor offers precise angular control and is widely used in robotics and automation systems. In this setup, it enables automated rotation or movement of internal components (such as the sticky sheet roll), facilitating a hands-free trap change every four hours, without manual intervention.

Specifications:

Operating Voltage: 4.8V to 7.2V

Torque: 9.4 kg·cm at 4.8V; 11 kg·cm at 6V

Speed: 0.19 sec/60° at 4.8V; 0.14 sec/60° at 6V

Rotation Range: 180°

Control Signal: PWM (Pulse Width Modulation)

Weight: 55 g

Applications:
The MG996R is widely used in robotic arms, biped robots, and precision automation systems, making it an ideal fit for our automated pest trap mechanism that requires reliable, controlled movement in agricultural environments.

\subsection{\textbf{Sensors}} 
 DHT22 Sensor has been used for our device to measure the temperature and humidity that influences pest behaviours. The DHT22 is a basic and low-cost sensor used for measuring both temperature and humidity. It provides a digital output, making it easy to interface with microcontrollers such as Arduino or Raspberry Pi. The sensor communicates over a single-wire interface, transmitting temperature and humidity data as a digital signal without requiring any additional components like an analog-to-digital converter. Its stable readings and broad sensing range make it ideal for use in open field conditions. 
 pecifications:

\textbf{Humidity Range:} 0--100\% RH ($\pm$2\% typical, max $\pm$5\% RH)

\textbf{Temperature Range:} 0--50\,\textdegree C ($\pm$0.5\,\textdegree C)

\textbf{Operating Voltage:} 3.3--6\,V\,DC

\textbf{Sensing Interval}: ~2 seconds per reading

\textbf{Output Signal}: Digital (via single-wire bus)

\subsection{\textbf{Solar Panel}}
Solar panel is used in our device to provide the power supply. It converts sunlight into electrical energy,  providing a renewable 
and sustainable power source for our work. It is ideal for our outdoor deployment in the fields and such remote locations. 

\textbf{Specifications:}
\begin{itemize}
\item \textbf{Type:} Monocrystalline, polycrystalline, or thin-film.
\item \textbf{Power Output:} Typically ranges from 5,W to 300,W, depending on size and type.
\item \textbf{Voltage:} Commonly available in 12,V or 24,V systems.
\item \textbf{Efficiency:} Varies by type, typically 15
\item \textbf{Lifespan:} 25 years or more with proper maintenance.
\end{itemize}

\textbf{Applications:}
\begin{itemize}
\item Solar panels can be used to power microcontrollers like the Raspberry Pi and Arduino, as well as sensors and small automation devices.
\item They are commonly used in solar-powered chargers, smart irrigation systems, garden lights, and remote weather stations, enabling energy independence and reducing reliance on conventional electricity sources.
\end{itemize}

\begin{figure}
    \centering
    \includegraphics[width=0.5\linewidth]{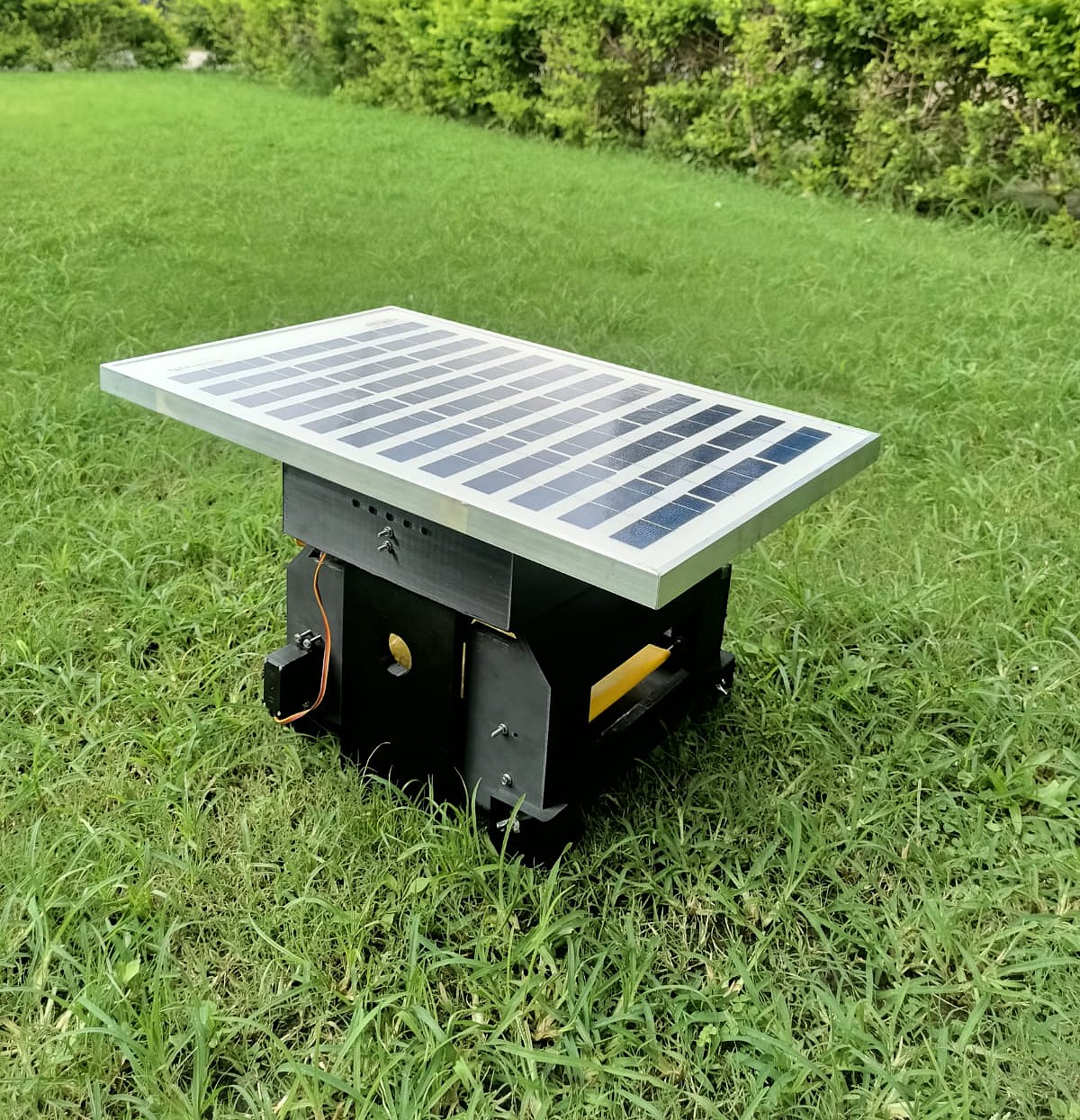}
    \caption{Deployed PaiMonitor insect monitoring device positioned in a field environment for real-time pest detection}
    \label{fig:enter-label}
\end{figure}

\subsection{\textbf{Software, Communication Programming \& OS}}

The software of PaiMonitor has a wireless, antenna-free communication setup with an easy installation. Raspberry Pi runs Raspbian OS on Python-based control scripts. For controllers, we use Arduino Nano and Raspberry Pi 4 Model B.

\begin{itemize}
\item {\texttt{ \textbf{ Raspberry Pi 4 Model B}}}: The  Raspberry  Pi  4  Model  B  is a versatile single-board computer that consists of improved performance and enhanced connectivity options and supports multiple display configurations, making it an excellent choice for the Pai Monitor device. It has a CPU with a Quad-core ARM Cortex-A72 processor, a clock speed of up to 1.5 GHz, and 4 GB of RAM. It uses a  MicroSD card slot for OS and file storage, and also consists of USB 3.0 ports for external drives. It works easily on Wifi, Bluetooth and Gigabit ethernet.

\item{\texttt{\textbf{Arduino Nano}}}: The  Arduino  Nano is a small,  compact microcontroller board that is designed for easy integration into various applications. It consists of a CPU with an ATmega328P microcontroller, a clock speed of 16 MHz, 32 KB flash memory (2 KB used by bootloader), 2 KB SRAM and 1 KB EEPROM. Its small size and flexibility make it ideal for compact electronic devices such as Pai Monitor. 
\end{itemize}

\section{\textbf{Working Mechanism of Real-Time Insect  Trap Monitoring Device}}

The Real-Time Insect Trap Monitoring Device is designed to automate the process of pest detection and provide remote monitoring through cloud services. It integrates a Raspberry Pi, Arduino Nano, Camera Module, Servo Motor, DHT22 Sensor, 12V Light Control System, and AWS Cloud to offer a complete real-time monitoring solution. 

1. \textbf{Insect Attraction using 12V Light} : Strip A 12V LED strip is used to attract flying insects, especially during nighttime or low-light conditions.
The XH-M131 Light Control Module automatically switches ON the light during low ambient light levels and switches it OFF when sufficient natural light is available.
This ensures continuous insect attraction while optimizing energy consumption.

2. \textbf{Environmental Monitoring with DHT22 Sensor} : The DHT22 Sensor continuously measures the ambient temperature and relative humidity near the sticky trap.
Environmental conditions like temperature and humidity greatly influence insect activity.
The sensor readings are sent to the Raspberry Pi, logged locally, and transmitted to the AWS Cloud.
This data helps in analyzing the correlation between pest activity and environmental factors.

3. \textbf{Camera-Based Monitoring} : A Raspberry Pi with a connected camera module is responsible for capturing images of the insects trapped on a yellow sticky trap. The sticky trap is a proven method to attract flying pests due to its bright yellow colour, which insects are drawn to. The camera continuously monitors the trap and captures images at regular intervals.

4.\textbf{Image Processing and Detection} :
Once the images are captured, they are sent to the Raspberry Pi for basic image processing. The Pi identifies the presence of insects on the sticky trap. For more advanced image analysis, such as identifying insect types or counting, the images are uploaded to an AWS cloud server for further processing using machine learning algorithms.

5. \textbf{Servo Motor Control for Trap Movement}: The sticky trap is attached to a servo motor, which an Arduino Nano controls. The servo motor moves the sticky trap either horizontally or vertically, ensuring that the entire surface of the trap is exposed to the camera. This allows for a more thorough examination of the trap and ensures that insects on different parts of the surface are monitored. The movement of the trap is triggered by a predefined schedule or after each image capture to ensure that the camera gets a view of the entire sticky surface. The Arduino Nano communicates with the Raspberry Pi to synchronise the motor movements with the image capture process.

6.\textbf{Data Transmission to AWS}: Captured images and data are transmitted to AWS for storage and further processing. AWS IoT services enable the device to send real-time data to the cloud, where the images can be analyzed or viewed remotely. This allows farm owners or pest control personnel to monitor pest activity without physically visiting the trap.

7. \textbf{Remote Monitoring and Notifications }:
The captured data—images, insect counts, temperature, and humidity—is sent to the AWS cloud and displayed on a real-time dashboard. Users can remotely monitor pest activity and environmental conditions from anywhere. When insect levels exceed set thresholds or specific conditions are detected, the system sends instant alerts via SMS, email, or the dashboard for timely action.
8. \textbf{Use of GSM Module (Quectel EC200U) for Internet Connectivity and GNSS Functionality} :
The Quectel EC200U 4G/GSM GNSS module is employed in the system to provide the Raspberry Pi with internet connectivity and GPS-based location tracking in remote agricultural environments where Wi-Fi access is often unavailable. This module supports LTE Cat 1 networks and enables real-time transmission of environmental sensor data and insect trap images to the AWS Cloud using communication protocols like HTTP, MQTT, and TCP/IP. In addition to internet access, the EC200U also features an integrated GNSS interface that provides accurate geolocation (GPS) data, which is used to geotag trap locations. This dual functionality ensures that the monitoring system operates effectively even in rural or isolated conditions, making it highly suitable for precision agriculture and pest surveillance applications.

\begin{figure}
    \centering
    \includegraphics[width=0.5\linewidth]{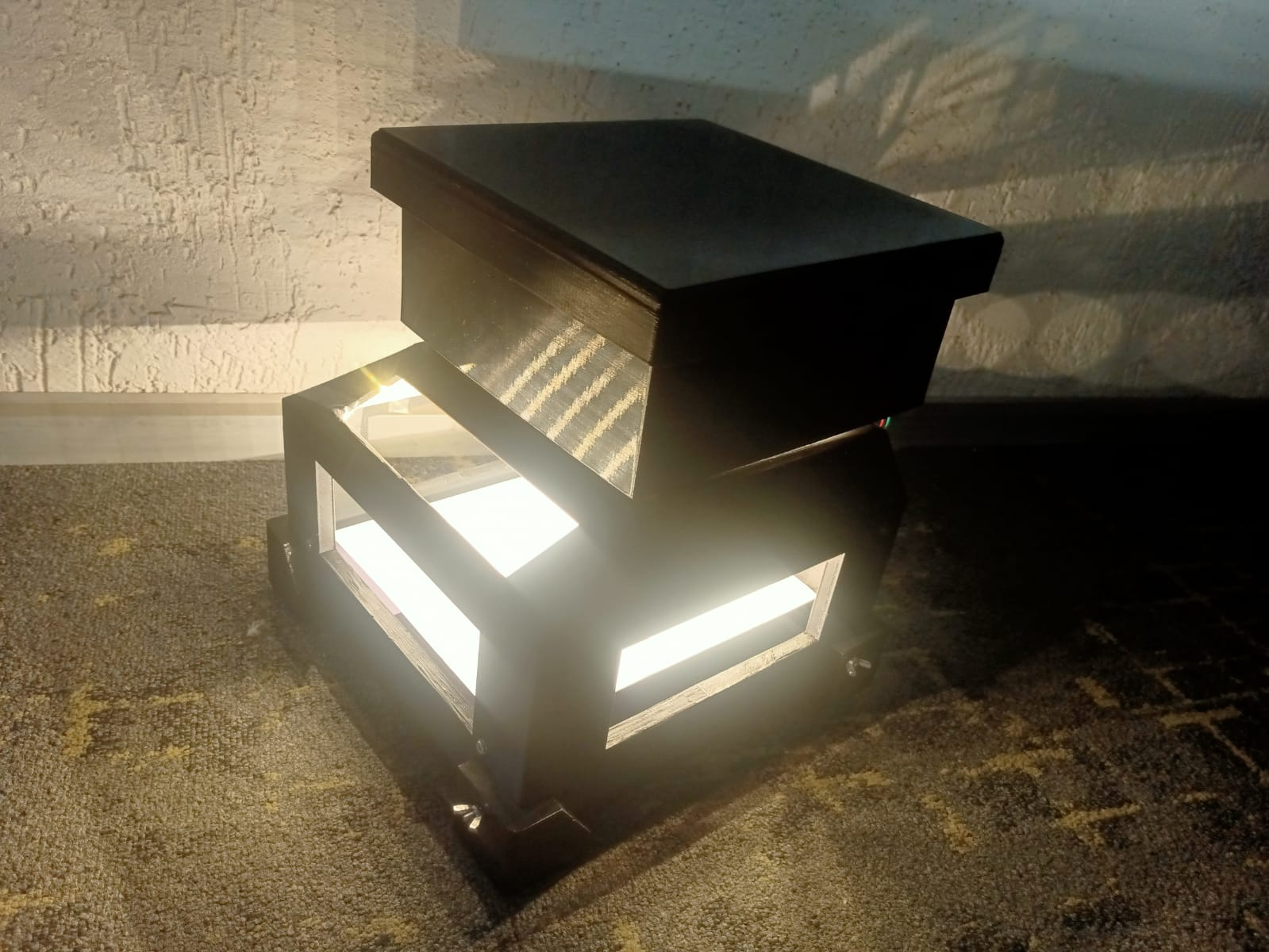}
    \caption{PaiMonitor device deployed at night, illuminated for continuous pest monitoring}
    \label{fig:enter-label}
\end{figure}

\section{\textbf{Deployment and Use Case Scenario}}

To evaluate its field applicability, the PaiMonitor device was deployed for an initial pilot trial in agricultural plots associated with the Indian Council of Agricultural Research (ICAR). The trial lasted 72 hours, during which the system autonomously captured high-resolution images of a sticky trap mounted within the setup. Using a Raspberry Pi microcontroller, the device triggered image capture at hourly intervals, enabling continuous visual documentation of insect activity on the trap surface.

A key feature of the system is its automated trap replacement mechanism. Using an MG996R servo motor, the supporting rods rotated to switch out the sticky traps twice every 48 hours, thereby ensuring uninterrupted monitoring without manual intervention. The traps were coated with a high-performance adhesive, Barrix Glue, produced by Barrix Agro Sciences Pvt. Ltd., Bangalore. This formulation contains 300 mL of 2k cps polyisobutene polymer and is entirely free of insecticides. Its non-drying, waterproof nature and thermal stability (up to 60°C) make it highly suitable for prolonged field deployments. Additionally, its proven ability to attract and trap a wide range of insect pests from a considerable distance adds significant value to the monitoring process.

The deployment successfully recorded the presence of various insect species such as cow bugs, pumpkin beetles, onion and melon thrips, chilli thrips, leafhoppers, fungus gnats, capsids, jassids, fruit flies, cucumber beetles, psyllids, and certain parasitic wasps. This makes the system broadly applicable across major crop categories, including cereals, pulses, vegetables, oilseeds, and even commercial and horticultural crops.

Annotated diagrams and images of the deployed device during this field trial are included below to illustrate the hardware design, trap rotation mechanism, and insect capture results.

\begin{figure}
    \centering
    \includegraphics[width=0.5\linewidth]{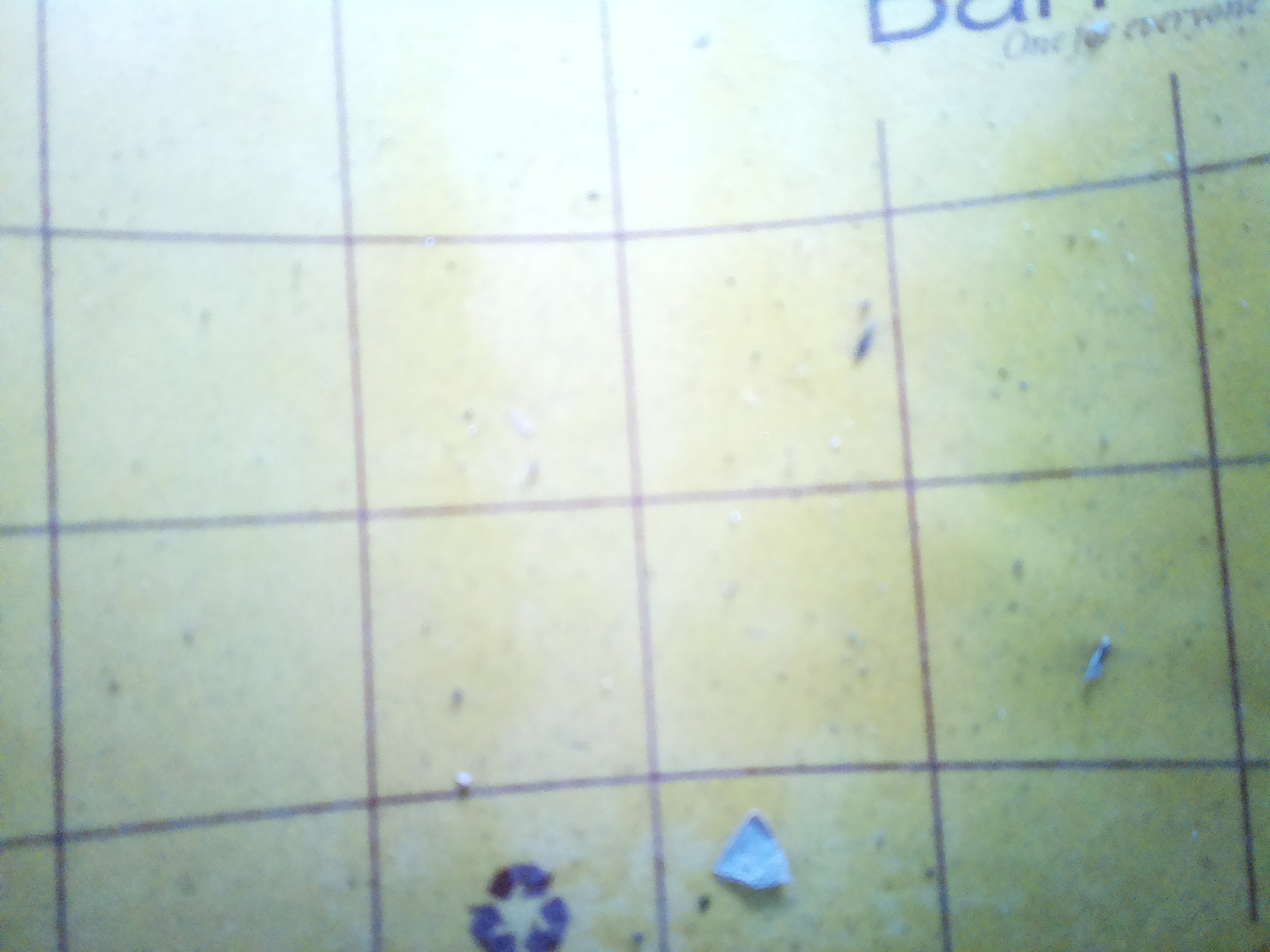}
    \caption{Image captured by the PaiMonitor device during field deployment, showing whiteflies trapped on the adhesive surface}
    \label{fig:enter-label}
\end{figure}
\section{System overview}
\label{sec:system}

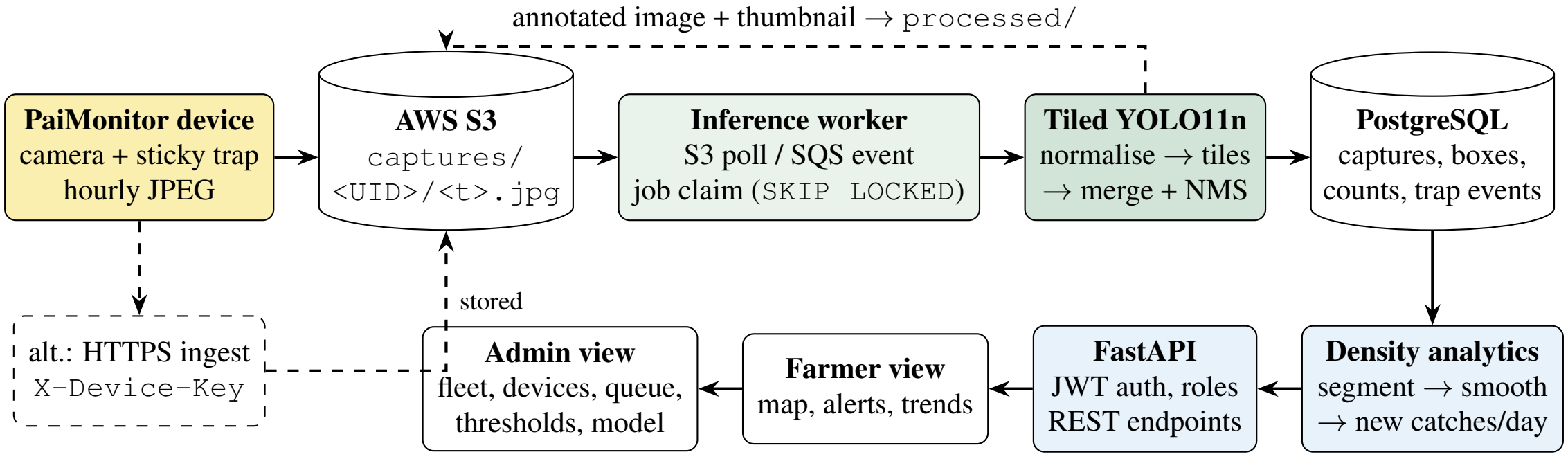
\begin{figure*}[t]
\centering
\begin{tikzpicture}[
  font=\footnotesize,
  box/.style={draw, rounded corners=3pt, align=center, minimum height=1.05cm, inner sep=4pt, fill=white},
  store/.style={draw, cylinder, shape border rotate=90, aspect=0.18, align=center, minimum height=1.1cm, minimum width=1.6cm, fill=white},
  arr/.style={-{Stealth[length=2mm]}, thick},
  node distance=0.55cm and 0.42cm]
  \node[box, fill=pmyellow!35] (dev) {\textbf{PaiMonitor device}\\camera + sticky trap\\hourly JPEG};
  \node[store, right=of dev] (s3) {\textbf{AWS S3}\\\texttt{captures/}\\\texttt{<UID>/<t>.jpg}};
  \node[box, right=of s3, fill=pmgreen!10] (wk) {\textbf{Inference worker}\\S3 poll / SQS event\\job claim (\texttt{SKIP LOCKED})};
  \node[box, right=of wk, fill=pmgreen!20] (det) {\textbf{Tiled YOLO11n}\\normalise $\to$ tiles\\$\to$ merge + NMS};
  \node[store, right=of det] (db) {\textbf{PostgreSQL}\\captures, boxes,\\counts, trap events};
  \node[box, below=0.9cm of db, fill=pmblue!10] (an) {\textbf{Density analytics}\\segment $\to$ smooth\\$\to$ new catches/day};
  \node[box, left=of an, fill=pmblue!10] (api) {\textbf{FastAPI}\\JWT auth, roles\\REST endpoints};
  \node[box, left=of api] (far) {\textbf{Farmer view}\\map, alerts, trends};
  \node[box, left=of far] (adm) {\textbf{Admin view}\\fleet, devices, queue,\\thresholds, model};
  \node[box, below=0.9cm of dev, dashed] (http) {alt.: HTTPS ingest\\\texttt{X-Device-Key}};
  \draw[arr] (dev) -- (s3);
  \draw[arr] (s3) -- (wk);
  \draw[arr] (wk) -- (det);
  \draw[arr] (det) -- (db);
  \draw[arr] (db) -- (an);
  \draw[arr] (an) -- (api);
  \draw[arr] (api) -- (far);
  \draw[arr] (far) -- (adm);
  \draw[arr, dashed] (dev) -- (http);
  \draw[arr, dashed] (http.east) -| node[pos=0.75, right, font=\scriptsize]{stored} (s3.south);
  \draw[arr, dashed] (det.north) |- ++(0,0.45) -| node[pos=0.25, above]{annotated image + thumbnail $\to$ \texttt{processed/}} (s3.north);
\end{tikzpicture}
\caption{PaiMonitor architecture. Devices push hourly trap images to S3 (or to an HTTPS ingest endpoint). A worker registers each new object, runs the tiled detector, and stores detections, per-species counts and annotated images. Analytics convert cumulative counts to density, which the API serves to role-specific dashboards.}
\label{fig:arch}
\end{figure*}

\Cref{fig:arch} shows the architecture. It is designed for low-cost field hardware with intermittent connectivity, and for a cloud back-end that can scale horizontally.

\paragraph{Device.}
Each PaiMonitor unit holds a yellow or blue $20\times15$\,cm sticky sheet in front of a fixed camera. Every hour it captures an image, writes it to a local spool, and uploads it to \texttt{s3://bucket/captures/}\allowbreak\texttt{<UID>/}\allowbreak\texttt{<YYYYmmddTHHMMSS>.jpg} (UTC). Images that fail to upload stay in the spool and are retried, which tolerates patchy rural 4G. Alternatively a device can \texttt{POST} images to an HTTPS endpoint authenticated with a per-device key, so it needs no cloud credentials.

\paragraph{Ingestion and inference.}
A stateless worker discovers new objects, either by listing the capture prefix periodically or by consuming S3 \textit{ObjectCreated} notifications from an SQS queue. It parses the device UID and timestamp from the key and registers a \emph{pending} capture.
Workers claim pending captures in timestamp order with row-level locks (\texttt{SELECT \dots{} FOR UPDATE SKIP LOCKED}), so multiple workers can run in parallel without coordination.
For each capture the worker runs the detector (\cref{sec:model}), stores every bounding box with its class and confidence plus the per-species counts, and writes an annotated image and a thumbnail back to S3.
Failures are recorded per capture and can be reprocessed from the admin interface. Updating the model therefore requires only replacing the weight file and, optionally, reprocessing history.

\paragraph{Data model.}
The relational schema contains \emph{users} (role \texttt{farmer} or \texttt{admin}), \emph{devices} (UID, location, crop, trap colour, owner, API key, last-seen time), \emph{captures} (timestamp, object keys, status, per-species counts, model version), \emph{detections} (one row per insect), \emph{trap changes} (manual sheet-replacement events) and \emph{settings} (per-crop thresholds and advisory text).

\section{Insect detection model}
\label{sec:model}

\subsection{Target classes}
We target five classes that matter for tomato IPM and are commonly caught on coloured traps (\cref{tab:classes}).
The ``moth'' class covers small lepidopterans such as \textit{Tuta absoluta} and pink-bollworm-sized moths. Larger moths are normally monitored with pheromone lures, and finer distinction would need more resolution and real data.

\begin{table}[t]
\centering\small
\caption{Target classes, typical trap colour and the body lengths used by the generator. At the working resolution of $\approx$10\,px/mm a whitefly spans only 10--15\,px.}
\label{tab:classes}
\begin{tabular}{@{}llcc@{}}
\toprule
Class & Main trap & Length (mm) & Pixels \\
\midrule
Whitefly & yellow & 1.0--1.5 & 10--15 \\
Thrips & blue & 1.0--1.8 & 10--18 \\
Aphid (winged/wingless) & yellow & 1.5--2.4 & 15--24 \\
Jassid / leafhopper & yellow & 2.5--3.5 & 25--35 \\
Moth (\textit{Tuta}-sized) & either & 6.0--9.0 & 60--90 \\
\bottomrule
\end{tabular}
\end{table}

\subsection{Domain-randomised synthetic training data}
\label{sec:synth}
When this work was done, PaiMonitor images were available only unlabelled. To make the full pipeline work and serve as a pre-training stage, we built a procedural generator for sticky-trap images following the domain-randomisation principle \cite{tobin2017domain}. Each image is composed as follows.

\begin{itemize}
  \item \textbf{Trap background.} Yellow or blue base colour with random hue jitter, illumination gradients and vignetting, paper and glue texture noise, optional printed 25\,mm grid lines, glue bubbles, dust specks and plant fibres.
  \item \textbf{Insects.} Each class is drawn from a parametric morphology model at $4\times$ supersampling, with an alpha mask:
    \begin{itemize}
      \item whitefly: paired white wings forming a rounded delta, a yellow body and eyes
      \item thrips: a slender segmented abdomen, fringed wings and pale or dark colour morphs
      \item aphid: a pear-shaped body, legs, antennae and cornicles, with green or black and winged or wingless morphs
      \item jassid: a green wedge body with a broad head
      \item moth: folded mottled wings with a fringe and swept-back antennae
    \end{itemize}
  \item \textbf{Placement.} Insects are rotated uniformly, scaled to their physical size, softly blurred and shadowed, and pasted with limited overlap. Species are sampled according to trap colour (yellow traps favour whitefly, aphid and jassid; blue traps favour thrips), and random dense clusters simulate outbreaks.
  \item \textbf{Hard negatives.} Unlabelled non-target flies, debris and grid lines teach the detector what \emph{not} to count.
  \item \textbf{Camera model.} Specular glare from the glue, defocus blur, sensor noise, exposure changes and JPEG re-compression at quality 55--95.
\end{itemize}

\begin{figure}[t]
\centering
\includegraphics[width=\linewidth]{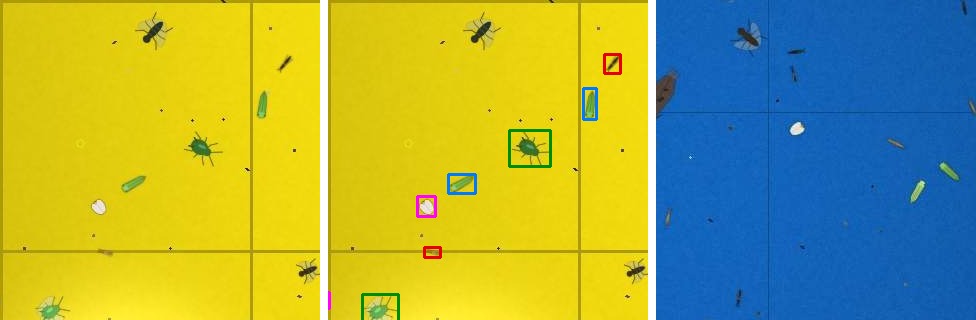}\\[3pt]
\includegraphics[width=\linewidth]{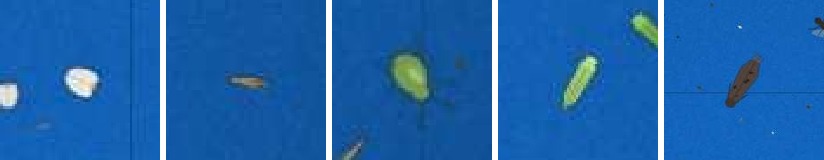}
\caption{Top: synthetic yellow tile, the same tile with ground-truth boxes (magenta whitefly, red thrips, green aphid, blue jassid), and a blue tile. Unboxed flies are non-target distractors. Bottom: magnified examples of whitefly, thrips, aphid, jassid and moth.}
\label{fig:synth}
\end{figure}

\Cref{fig:synth} shows examples. The training set contains 500 tiles of $640\times640$\,px (60\% yellow), with 11{,}225 labelled insects. The validation set contains 60 tiles with 1{,}155 insects. A separate test set of 12 full-size $2000\times1500$\,px traps contains 2{,}717 insects with known counts per species.

\subsection{Detector and training}
\begin{figure}[t]
\centering
\includegraphics[width=\linewidth]{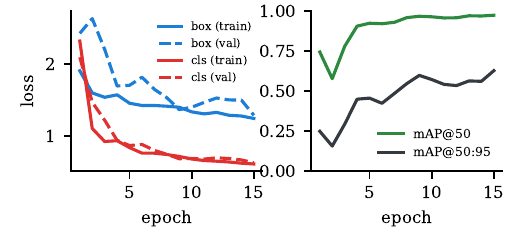}
\caption{Training curves: box and classification losses (left) and validation mAP (right).}
\label{fig:curves}
\end{figure}

We use YOLO11n \cite{jocher2024yolo11} (2.61\,M parameters, 6.6\,GFLOPs at 640\,px), initialised from COCO-pretrained weights, with a five-class head.
Training ran for 15 epochs at $640\times640$ with batch size 8 on CPU only (2 vCPU, Intel Xeon @2.1\,GHz), taking 58.6\,min in total, to show that the model can be produced without a GPU.
Because trap images have no natural orientation, augmentation uses full $\pm180^\circ$ rotation, vertical and horizontal flips, $\pm30\%$ scale and HSV jitter (hue 0.02, saturation 0.5, value 0.35). Mosaic augmentation is used except in the last three epochs.
\Cref{fig:curves} shows the training curves.

\subsection{Tiled inference at normalised physical resolution}
\label{sec:tiling}
Shrinking a full trap photo to the detector's 640\,px input would reduce a whitefly to 3--4\,px and make it undetectable. We therefore normalise and tile instead, in the spirit of SAHI \cite{akyon2022sahi}.
Let an input image have size $H_0\times W_0$. It is resampled by $s = L/\max(H_0,W_0)$, with $L=2000$, so that a $20$\,cm trap filling the frame is imaged at about $10$\,px/mm, matching the training scale. $L$ is configurable for traps that occupy less of the frame.
The resampled image is covered by tiles of size $T=640$ with stride $T(1-o)$ and overlap $o=0.2$, with the last row and column aligned to the image border. A $2000\times1500$ image gives 12 tiles, inferred in batches of 8.

Insects cut by a tile boundary inside the image would otherwise be detected as fragments. We discard any box that lies within $m=2$\,px of an \emph{internal} tile edge, because the neighbouring tile contains that insect completely given $oT=128$\,px overlap $\gg$ the largest insect.
The remaining boxes are shifted to global coordinates, merged with class-wise non-maximum suppression (IoU 0.45), and divided by $s$. The count of species $k$ in image $t$, $C_t^k$, is the number of surviving boxes of class $k$ with confidence $\ge 0.30$.

\section{From cumulative counts to insect density}
\label{sec:density}

Insects caught on a sticky sheet stay there, so $C_t^k$ is \emph{cumulative}: it counts all insects of species $k$ caught since the sheet was installed. What a farmer needs is the \emph{rate} of new catches, measured in insects per trap per day, because this is what action thresholds are defined against.
Differencing consecutive counts directly fails for three reasons.
(i) Detection noise of $\pm1$--2 insects between frames creates spurious positive increments. If negative differences are clipped to zero, these add up over time into a positive bias.
(ii) Sheet replacement makes $C_t^k$ drop to near zero. A farmer may record it in the dashboard, but often will not.
(iii) A single bad frame (glare, condensation, a leaf in view) can look like a replacement.

\paragraph{Segmentation.}
The time series of a device is split into \emph{segments}, one per sheet. A manual trap-change event at time $\tau$ starts a new segment at the first capture with $t\ge\tau$.
In addition, an \emph{automatic reset} is flagged at capture $i$ when the visible total $N_i=\sum_k C_i^k$ satisfies
\begin{equation}
N_i < \rho\,P_i,\quad N_{i+1} < \rho\,P_i,\quad P_i>n_{\min},
\label{eq:reset}
\end{equation}
where $P_i=\max(N_{i-3},N_{i-2},N_{i-1})$, $\rho=0.5$ and $n_{\min}=20$.
Requiring the \emph{next} frame to confirm the drop rejects single bad frames. Only the first capture of a run of flagged captures starts a segment, and automatic resets within two captures of a manual event are ignored.

\paragraph{Monotone smoothing.}
Within a segment, each species series is first filtered with a centred rolling median of width 3. Then its running maximum is taken:
\begin{equation}
\tilde C_i^k = \max_{j\le i}\ \operatorname{med}\!\left(C_{j-1}^k, C_j^k, C_{j+1}^k\right).
\end{equation}
The median removes isolated false positives and negatives. The running maximum encodes the physical constraint that a trap's count cannot decrease.

\paragraph{New catches and density.}
The new catches attributed to capture $i$ are $\Delta_i^k=\tilde C_i^k-\tilde C_{i-1}^k\ (\ge 0)$, with $\Delta^k$ for the first capture of a segment equal to $\tilde C^k$ itself.
Density over a calendar bucket $B$ (a day, ISO week or month, in local time) is $D_B^k=\sum_{i\in B}\Delta_i^k$, and the rate is $D_B^k/|B|_{\text{days}}$.
A species triggers an alert when its new catches in the trailing 24\,h exceed the configured threshold $\theta_{\text{crop}}^k$. A ``watch'' state is shown above $0.7\,\theta$.
Because hourly captures are timestamped, the same $\Delta_i^k$ also gives a diurnal flight-activity profile. For example, it separates the dusk and dawn flight of \textit{Tuta}-type moths from daytime whitefly activity.

\section{Dashboard implementation}
\label{sec:dashboard}

The back-end is a FastAPI service with SQLAlchemy models (SQLite for development, PostgreSQL in production). It uses PBKDF2 password hashing and JWT bearer tokens. Every device-scoped endpoint checks ownership, so a farmer can see only devices assigned to them.
The front-end is a dependency-light single-page application (vanilla JavaScript, Leaflet for maps, Chart.js for charts) served by the same process.
The whole stack ships as three containers (API, worker, PostgreSQL) with Docker Compose.

\begin{figure*}[t]
\centering
\begin{subfigure}[t]{0.49\textwidth}\centering
\includegraphics[width=\linewidth]{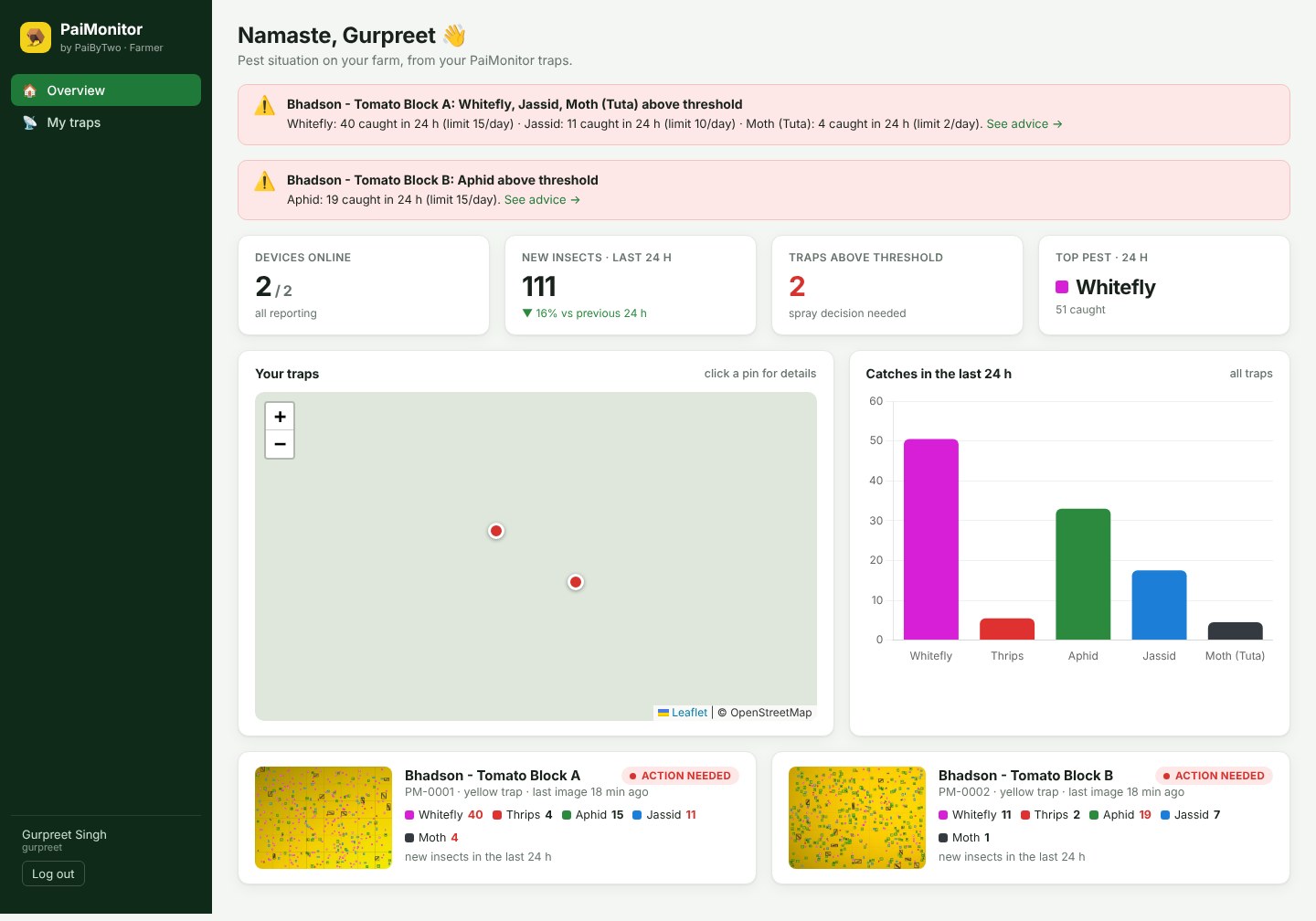}
\caption{Farmer overview: threshold alerts, key indicators, trap map, species catches in the last 24\,h and trap cards.}
\label{fig:farmer}
\end{subfigure}\hfill
\begin{subfigure}[t]{0.49\textwidth}\centering
\includegraphics[width=\linewidth]{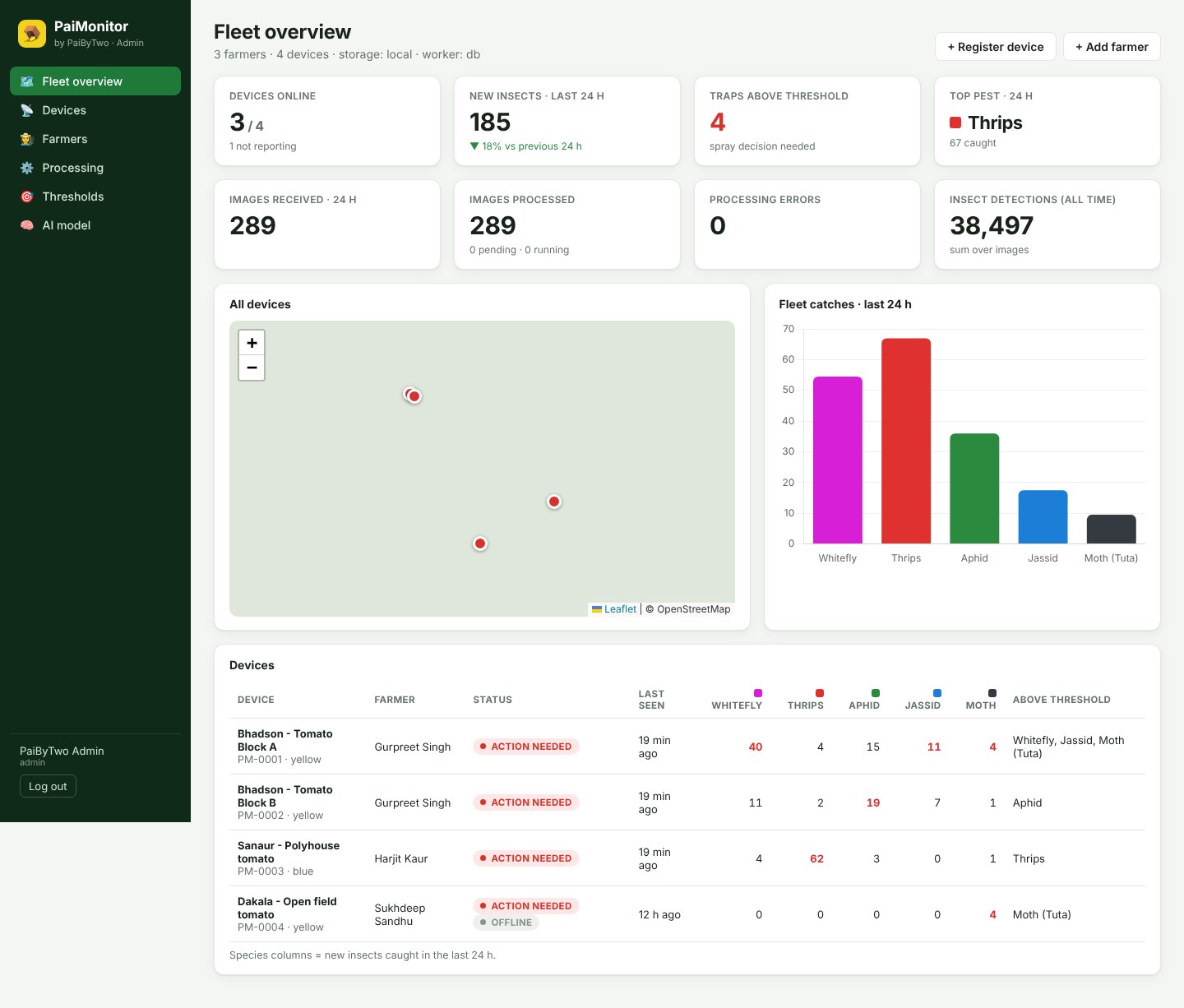}
\caption{Administrator fleet overview: pipeline statistics, all-device map and per-device, per-species catches in the last 24\,h.}
\label{fig:admin}
\end{subfigure}
\caption{PaiMonitor dashboard views. Data in \cref{fig:dash,fig:trap} come from a simulated fleet of four tomato-field devices over 12 days (map tiles not rendered in the offline screenshot).}
\label{fig:dash}
\end{figure*}

\begin{figure}[t]
\centering
\includegraphics[width=\linewidth]{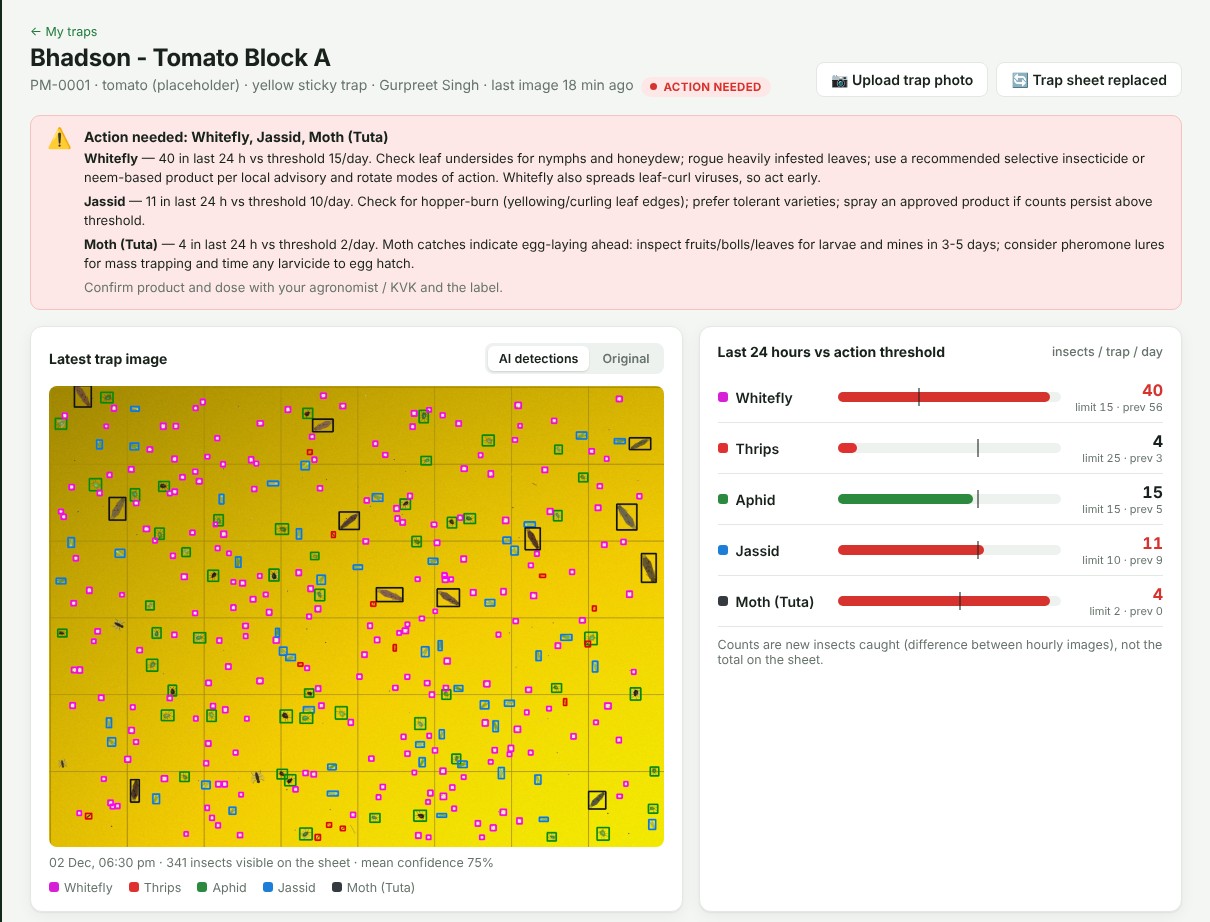}\\[2pt]
\includegraphics[width=\linewidth]{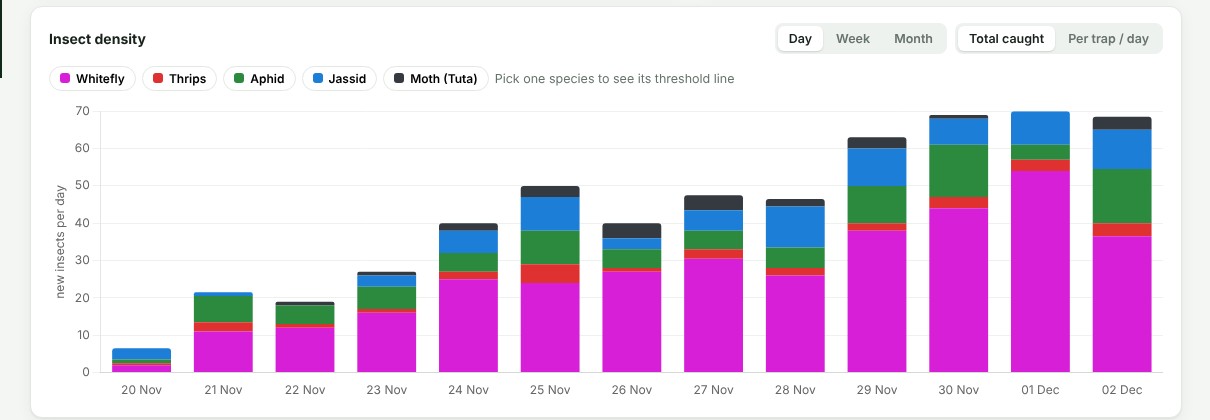}
\caption{Trap page. Top: advisory banner, latest image with per-insect detections (box colour = species) and 24\,h catches against thresholds. Bottom: density chart (day/week/month, total or per trap per day), stacked by species.}
\label{fig:trap}
\end{figure}

\paragraph{Farmer view} (\cref{fig:farmer,fig:trap}).
\begin{itemize}
  \item \textbf{Overview:} an alert banner for each trap above threshold; key indicators (devices online, new insects in the last 24\,h with the change from the previous 24\,h, traps above threshold, top pest); a map of the farmer's traps coloured by status; and per-trap cards.
  \item \textbf{Trap page:}
    \begin{itemize}
      \item the latest image with AI detections overlaid (switchable to the original)
      \item per-species 24\,h catches drawn against their thresholds, with advisory text
      \item the density chart with day, week and month aggregation, either as totals or per trap per day, filterable by species with a threshold line
      \item the diurnal activity chart, the sheet history and an hourly image timeline
    \end{itemize}
    The farmer can also upload a phone photo of the trap, which is analysed straight away, and record a sheet replacement.
\end{itemize}

\paragraph{Administrator view} (\cref{fig:admin}).
\begin{itemize}
  \item fleet-wide indicators, an all-device map and a table of 24\,h catches by device and species
  \item device registration, farmer assignment and API-key rotation
  \item user management
  \item a processing-queue monitor with per-image error messages and reprocessing
  \item editors for per-crop thresholds and advisory text
  \item model information (weights, version hash, validation metrics)
\end{itemize}

\section{Experiments}
\label{sec:experiments}

All experiments ran on a 2-vCPU Intel Xeon (2.1\,GHz) virtual machine without a GPU. All data are synthetic (\cref{sec:synth}); \cref{sec:discussion} discusses what this implies.

\subsection{Detection}
\Cref{tab:det} reports per-class precision, recall and mAP on the validation tiles.
Whitefly, aphid, jassid and moth are detected almost perfectly (mAP@50 $\ge 0.997$).
Thrips is clearly the hardest class (mAP@50 0.883, recall 0.842). At 10--18\,px it is the smallest and most slender insect, and its dark morph resembles the debris specks and dark fly distractors.
The lower mAP@50:95 (0.629 overall) shows that box \emph{localisation} of tiny objects is imprecise at strict IoU, but this has little effect on counting.

\begin{table}[t]
\centering\small
\caption{Detection results on the validation set (60 tiles, 1{,}155 insects).}
\label{tab:det}
\begin{tabular}{@{}lrcccc@{}}
\toprule
Class & Inst. & P & R & mAP@50 & mAP@50:95 \\
\midrule
Whitefly & 327 & 0.999 & 0.997 & 1.000 & 0.610 \\
Thrips & 391 & 0.873 & 0.842 & 0.883 & 0.386 \\
Aphid & 195 & 0.977 & 0.990 & 0.997 & 0.675 \\
Jassid & 147 & 0.991 & 0.993 & 0.999 & 0.682 \\
Moth & 95 & 0.997 & 0.989 & 1.000 & 0.793 \\
\midrule
\textbf{All} & 1155 & 0.967 & 0.962 & \textbf{0.976} & \textbf{0.629} \\
\bottomrule
\end{tabular}
\end{table}

\subsection{Counting on full-size traps}
Counting matters more to the end user than detection quality. We define per-species count accuracy over a set of images as $1-\sum_t|\hat C_t^k-C_t^k| / \sum_t C_t^k$.
On the 12 held-out $2000\times1500$ traps (2{,}717 insects), the tiled detector reaches 98.5\% overall (\cref{tab:count}). The mean absolute count error is below one insect per trap for every class except thrips (2.1 per trap).

\begin{table}[t]
\centering\small
\caption{Per-species counts on 12 full-size test traps.}
\label{tab:count}
\begin{tabular}{@{}lrrcc@{}}
\toprule
Class & True & Pred. & MAE/trap & Count acc. \\
\midrule
Whitefly & 691 & 682 & 0.75 & 98.7\% \\
Thrips & 993 & 968 & 2.08 & 97.5\% \\
Aphid & 411 & 414 & 0.58 & 98.3\% \\
Jassid & 360 & 359 & 0.08 & 99.7\% \\
Moth & 262 & 262 & 0.00 & 100.0\% \\
\midrule
\textbf{All} & 2717 & 2685 & -- & \textbf{98.5\%} \\
\bottomrule
\end{tabular}
\end{table}

\subsection{Ablation: tiling}
\label{sec:exp-tiling}
\Cref{tab:tiling} compares the tiled pipeline with feeding the whole image to the same network at 640 and 1280\,px.
At 640\,px nearly every insect disappears (13.5\% count accuracy). At 1280\,px accuracy recovers to 83.8\%, but thrips counting remains poor (68.2\%).
Tiling at the training scale reaches 98.5\%, at a median cost of 1.14\,s per image on two CPU cores. That is negligible for hourly captures.

\begin{table}[t]
\centering\small
\caption{Count accuracy (\%) and median latency for whole-image versus tiled inference on the 12 full-size test traps.}
\label{tab:tiling}
\setlength{\tabcolsep}{4pt}
\begin{tabular}{@{}lccccccc@{}}
\toprule
Input & WF & Thr & Aph & Jas & Mo & All & s/img \\
\midrule
Whole, 640 & 1.7 & 32.3 & 1.5 & 7.2 & 0.4 & 13.5 & 0.06 \\
Whole, 1280 & 90.7 & 68.2 & 94.2 & 93.6 & 95.0 & 83.8 & 0.29 \\
\textbf{Tiled (ours)} & \textbf{98.7} & \textbf{97.5} & \textbf{98.3} & \textbf{99.7} & \textbf{100} & \textbf{98.5} & 1.14 \\
\bottomrule
\end{tabular}
\end{table}

\subsection{Density estimation}
To evaluate \cref{sec:density} end to end, we simulated three devices for six days with captures every 2\,h (219 images). New insects were added to a persistent virtual sheet according to species-specific, time-varying pressure and diurnal flight activity, so the true number of new catches per species per day is known.
Each device tests a different situation:
\begin{itemize}
  \item EV-1: a sheet replaced on day 3 and recorded by the farmer
  \item EV-2: a blue trap whose sheet is replaced on day 3 \emph{without} any event
  \item EV-3: constant pressure and no replacement
\end{itemize}
Every image passed through the real production path: storage, worker, detector, database and analytics.

\begin{figure}[t]
\centering
\includegraphics[width=\linewidth]{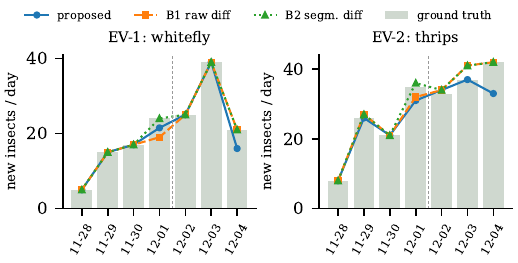}
\caption{Daily new catches: ground truth (bars) versus estimates for the dominant species of EV-1 (whitefly) and EV-2 (thrips). Both sheets were replaced on day 3; on EV-2 the replacement was detected automatically.}
\label{fig:density}
\end{figure}

We compare our method with two baselines.
\textbf{B1} differences consecutive counts and clips negative values to zero.
\textbf{B2} adds our segmentation to B1 but no smoothing.
\Cref{tab:density} and \cref{fig:density} report the results.
The proposed method has the lowest daily error (MAE 0.33 insects per species-day, against 0.46 for B1 and 0.40 for B2).
The baselines accumulate frame-to-frame noise into a positive bias of $+3.9\%$ and $+5.9\%$ of total catches.
The proposed method is slightly \emph{conservative} ($-4.1\%$). This reflects the detector's small undercount, which grows as sheets fill and insects begin to overlap (\cref{tab:count}), plus the running maximum's lag at the last capture of a segment.
The automatic reset rule found EV-2's unannounced replacement and raised no false resets on the other devices.
An earlier version of the rule compared each frame with a rolling \emph{median} of previous totals, and it fired twice on one replacement. This double-counted the first insects on the new sheet. Requiring a confirming next frame and keeping only the first flag of a run fixed it, which shows the value of testing the full pipeline end to end.

\begin{table}[t]
\centering\small
\caption{Daily new-catch estimation (3 devices $\times$ 7 calendar days $\times$ 5 species; 715 true new insects). $^{\dagger}$Mean absolute error in insects per species-day.}
\label{tab:density}
\begin{tabular}{@{}lccc@{}}
\toprule
Method & Est. total & Bias & MAE$^{\dagger}$ \\
\midrule
B1: raw difference & 743 & $+3.9\%$ & 0.46 \\
B2: segmented difference & 757 & $+5.9\%$ & 0.40 \\
\textbf{Proposed} & 686 & $-4.1\%$ & \textbf{0.33} \\
\bottomrule
\end{tabular}
\end{table}

\subsection{Throughput}
Including image decoding, inference, writing boxes and counts to the database, and encoding the annotated image and thumbnail, a single worker processed the 219 evaluation images in 301\,s (1.37\,s per image) on two CPU cores.
At one image per device per hour, one such worker can therefore serve roughly 2{,}600 devices. Workers scale horizontally through the lock-free job claim.

\section{Discussion and limitations}
\label{sec:discussion}

\paragraph{Synthetic-to-real gap.}
The main limitation of this study is that every quantitative result was obtained on synthetic images. The generator covers many sources of variation, including colour, lighting, glare, blur, compression, debris, distractors and morphs. Real traps still differ in insect texture and pose, glue ageing, dust, moisture, partly decomposed insects, other non-target species, and in the PaiMonitor camera's own optics.
The scores reported here should therefore be read as an \emph{upper bound under controlled variation} and as a check of the pipeline, not as field accuracy. Published field results for comparable tasks are lower: for example, \citet{laekeman2025species} report mAP@50 of 79--89\% for species-level thrips and whitefly detection on real yellow traps.
Our immediate next step is to label 150--300 PaiMonitor field images, fine-tune from the synthetic weights, and report field precision and recall, count accuracy, and agreement with manual counts by entomologists.

\paragraph{Taxonomic resolution.}
The five classes group several species. Telling \textit{Bemisia tabaci} from \textit{Trialeurodes vaporariorum}, or \textit{Frankliniella} from other thrips, likely needs higher optical resolution \cite{laekeman2025species}. Beneficial insects (e.g.\ \textit{Macrolophus}, \textit{Nesidiocoris} \cite{nieuwenhuizen2019dataset}) should also be added so that they are not counted as pests.

\paragraph{Crowding.}
As a sheet fills, insects overlap and the detector undercounts, which makes density estimates conservative. Replacing sheets earlier, or modelling occlusion, are possible remedies.

\paragraph{Thresholds.}
The action thresholds in the dashboard are configurable per crop. The default values are placeholders that must be replaced with economic threshold levels validated for each crop and region, ideally in collaboration with agricultural universities and extension services. Treatment recommendations remain the responsibility of qualified agronomists.

\paragraph{Edge deployment.}
The detector exports to ONNX, so inference could move onto the device. Only counts and thumbnails would then be uploaded, which saves bandwidth where connectivity is poor.


\section{\textbf{Conclusion}}

The PaiMonitor presents a strategic response to one of Indian agriculture’s persistent challenges accurate and timely pest detection. Developed with an emphasis on affordability, automation, and adaptability, this device merges the engineering of a device with ecological sensibility. It addresses not just the need for improved pest monitoring but also offers a way forward that is localized, sustainable, and scalable for Indian farming conditions. 

What sets the PaiMonitor apart is that it consists of a practical design and innovative features. Its automated, self-rotating sticky and pheromone trap system, powered by a servo motor, drastically reduces the need for manual scouting, a practice still common in most Indian fields. Additionally, the height-adjustable mechanism enables multi-layered pest detection across different crop types, from ground level to canopy. The integration of a soil sensor at the base allows simultaneous data capture from the soil surface, offering a holistic view of crop health. 

The use of 3D-printed components not only lowers production costs but also enables customization and ease of replication across diverse regions. Its structure is weather-resistant and built to reduce environmental noise during imaging, ensuring consistent data quality. The use of Barrix glue, a non-toxic, long-lasting adhesive, further aligns the device with eco-friendly agricultural practices by avoiding chemical insecticides. 

A key advancement lies in its image capture and cloud-based analysis capabilities. High-resolution images, taken every hour, can be processed and analyzed with software tools, allowing the identification of insect species. While expert entomologists and taxonomists can still review the results, much of the initial work is already efficiently automated, saving time and improving accuracy. 

In essence, PaiMonitor is more than a monitoring device; it’s a step towards smarter, superior agriculture. It empowers farmers with data-driven insights while reducing dependency on hazardous chemicals. As India moves toward more sustainable and precision-based farming, devices like this will play a vital role, not only in enhancing crop quality and yield but also in preserving the ecological balance. The model holds strong promise not just for India, but also for broader implementation across the Asia-Pacific region, where similar agricultural and environmental challenges are faced. 

PaiMonitor connects an hourly-imaging sticky-trap device to an actionable, role-based dashboard through a scalable cloud pipeline and a tiled YOLO11n detector for five tomato pests.
We showed that tiling at a normalised physical resolution is essential for counting 1--2\,mm insects. We also showed that per-image counts must be converted to density with explicit handling of accumulation, noise and sheet replacement before they can be compared with action thresholds.
The system runs end to end on modest CPU hardware.
Validation on real labelled field images is the next step, and the system is built to support it: model weights can be swapped and historical images reprocessed.




\section*{Code and data availability}
The synthetic data generator, training scripts, detector, back-end, dashboard and evaluation scripts are maintained by PaiByTwo Private Limited. [State availability here.]

\balance
\small
\bibliographystyle{plainnat}
\bibliography{refs}

\end{document}